\documentclass[conference]{IEEEtran}
\IEEEoverridecommandlockouts

\usepackage{amsmath,amssymb,amsfonts}
\usepackage{algorithmic}
\usepackage{graphicx}
\usepackage{textcomp}
\usepackage{xcolor}
\usepackage[numbers,sort&compress]{natbib}
\usepackage{booktabs}
\usepackage{orcidlink}
\usepackage{hyperref}   
\usepackage{cleveref}
\usepackage{bm}
\usepackage{orcidlink}
\usepackage{subcaption}
\usepackage{comment}
\usepackage{todonotes}

\usepackage{amsmath,amssymb}   
\usepackage{tikz}
\usetikzlibrary{positioning, arrows.meta}  

\definecolor{tabblue}{HTML}{1F77B4}
\definecolor{tabred}{HTML}{D62728}
\definecolor{tabgreen}{HTML}{2CA02C}

\def\BibTeX{{\rm B\kern-.05em{\sc i\kern-.025em b}\kern-.08em
    T\kern-.1667em\lower.7ex\hbox{E}\kern-.125emX}}
\begin{document}
\newcommand{\argmin}{\mathop{\mathrm{argmin}}} 

\title{Model Predictive Control with Spatial Semantic Pointers
\thanks{This work was supported by the Canada Research Chairs program, NSERC Discovery grants 261453, DGECR-2026-00110 and RGPIN-2026-05490, AFOSR grant FA9550-23-1-0644 and OGS graduate funding.
The authors acknowledge the Telluride Neuromorphic AI Workshop.
}
}

\makeatletter
\newcommand{\linebreakand}{%
  \end{@IEEEauthorhalign}
  \hfill\mbox{}\par
  \mbox{}\hfill\begin{@IEEEauthorhalign}
}
\makeatother

\author{\IEEEauthorblockN{Jens E. Pedersen}
\IEEEauthorblockA{\textit{Institute for Mechanical and Electrical Engineering} \\
\textit{University of Southern Denmark}\\
Odense, Denmark \\
jeped@sdu.dk \orcidlink{0000-0001-6012-7415}}
\and
\IEEEauthorblockN{Graeme Damberger}
\IEEEauthorblockA{\textit{Center for Theoretical Neuroscience} \\
\textit{University of Waterloo}\\
Waterloo, Canada \\
graeme.damberger@uwaterloo.ca \orcidlink{0009-0003-4280-2212}}
\linebreakand
\IEEEauthorblockN{Chris Eliasmith}
\IEEEauthorblockA{\textit{Depts of Philosophy and Systems Design Engineering} \\ 
\textit{Center for Theoretical Neuroscience} \\
\textit{University of Waterloo}\\
Waterloo, Canada \\
celiasmith@uwaterloo.ca \orcidlink{0000-0003-2933-0209}}
\and

\IEEEauthorblockN{P. Michael Furlong}
\IEEEauthorblockA{
\textit{National Research Council Canada}\\
\textit{Dept of Systems Design Engineering}\\
\textit{Centre for Theoretical Neuroscience}\\
\textit{University of Waterloo}\\
Waterloo, Canada \\
michael.furlong@nrc-cnrc.gc.ca \orcidlink{0000-0001-9503-8498}}
}

\maketitle

\begin{abstract}
Model-predictive control (MPC) requires repeated path integral evaluation, which is computationally expensive and difficult to parallelize on conventional hardware.
Prior neuromorphic approaches to MPC accelerate the optimization step directly, but remain limited to convex, quadratic cost functions.
Vector symbolic algebras (VSAs) provide a structured, high-dimensional representation that linearizes cost evaluation into a single inner product, replacing sequential trajectory integration with a learned linear map.
Candidate trajectory evaluation is trivially batched in VSA space, reducing to a single matrix-vector product.
We demonstrate that both the trajectory prediction and cost evaluation can be expressed in VSA space using a neural network, achieving a $1.5$--$1.9\times$ speedup over forward-simulation when candidates are evaluated sequentially and a $4.0$--$7.3\times$ speedup over an equally batched forward simulation pipeline on a GPU, at a measurable cost in control quality, tested on pendulum and skid-steer navigation tasks.
Our representation is algebraically structured, interpretable, and, because it is a neurosymbolic technique, naturally maps onto neuromorphic hardware, where parallel execution is expected to yield substantial further gains.
\end{abstract}


\section{Introduction}




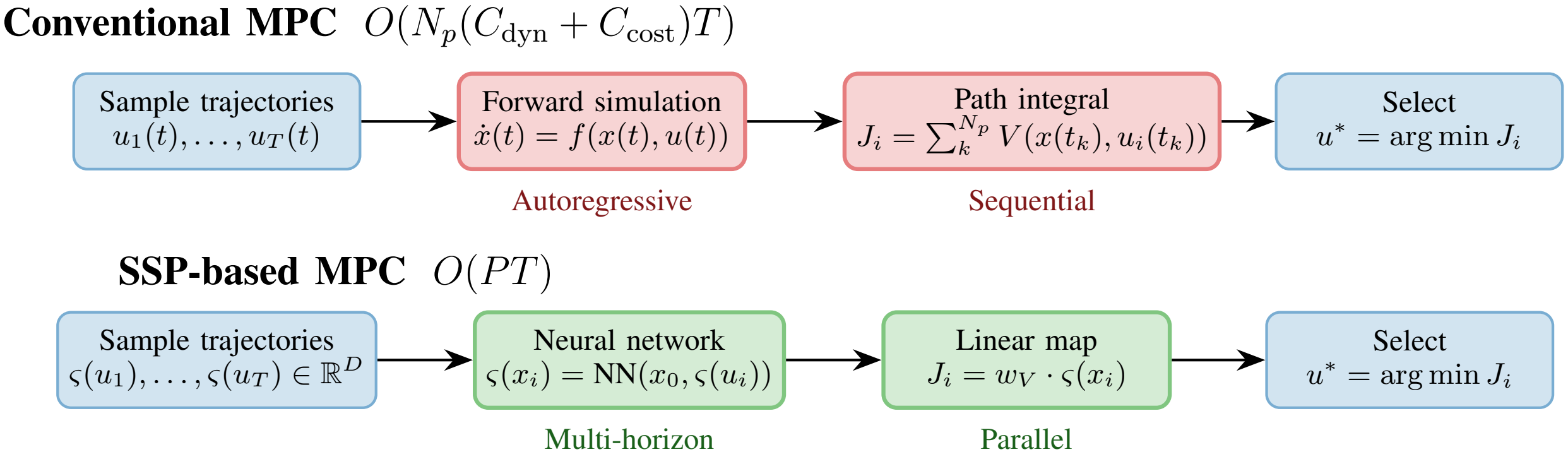
\begin{figure*}
    \centering
    \begin{tikzpicture}[
    node distance=1cm and 1cm,
    box/.style={rectangle, draw, rounded corners, minimum width=3cm, minimum height=1cm, align=center, font=\small},
    conventional/.style={box, fill=tabblue!20, draw=tabblue!60, thick},
    bottleneck/.style={box, fill=tabred!20, draw=tabred!60, very thick},
    ssp/.style={box, fill=tabgreen!20, draw=tabgreen!60, thick},
    accelerated/.style={box, fill=tabgreen!20, draw=tabgreen!60, very thick},
    arrow/.style={-{Stealth[length=3mm]}, thick},
    label/.style={font=\scriptsize, text width=2.5cm, align=center}
]

\node[font=\large\bfseries] at (1.1, 1.5) {Conventional MPC $\;O(N_{p}(C_\mathrm{dyn}+C_\mathrm{cost})T)$};

\node[conventional] (conv1) at (-0.5, 0.5) {Sample trajectories\\$u_1(t), \ldots, u_T(t)$};
\node[bottleneck, right=of conv1] (conv2) {Forward simulation\\$\dot{x}(t) = f(x(t), u(t))$};
\node[bottleneck, right=of conv2] (conv3) {Path integral\\$J_i = \sum_{k}^{N_{p}} V(x(t_{k}), u_i(t_{k}))$};
\node[conventional] (conv4) at (12.1, 0.5) {Select\\$u^* = \arg\min J_{i}$};

\draw[arrow] (conv1) -- (conv2);
\draw[arrow] (conv2) -- (conv3);
\draw[arrow] (conv3) -- (conv4);

\node[font=\large\bfseries] at (0.75, -1.1) {SSP-based MPC $\;O(PT)$};

\node[conventional] (ssp1) at (-0.5, -2) {Sample trajectories\\$\varsigma(u_1), \ldots, \varsigma(u_T) \in \mathbb{R}^{D}$};
\node[accelerated, right=of ssp1] (ssp2) {Neural network\\$\varsigma(x_i) = \text{NN}(x_0, \varsigma(u_{i}))$};
\node[accelerated, right=of ssp2] (ssp3) {Linear map\\$J_i = w_V \cdot \varsigma(x_i)$};
\node[conventional] (ssp4) at (12, -2) {Select\\$u^* = \arg\min J_i$};

\draw[arrow] (ssp1) -- (ssp2);
\draw[arrow] (ssp2) -- (ssp3);
\draw[arrow] (ssp3) -- (ssp4);

\node[font=\small, tabred!60!black, below=0.07cm of conv2] {Autoregressive};
\node[font=\small, tabred!60!black, below=0.07cm of conv3] {Sequential};
\node[font=\small, tabgreen!60!black, below=0.07cm of ssp2] {Multi-horizon};
\node[font=\small, tabgreen!60!black, below=0.07cm of ssp3] {Parallel};

\end{tikzpicture}
    \caption{Workflow comparison between conventional model predictive control (MPC) and the proposed spatial semantic pointer (SSP) based approach. Conventional MPC (top) evaluates trajectories sequentially through forward simulation and path integral computation. The SSP-based approach (bottom) leverages parallel neural network prediction and linear cost evaluation through vector symbolic algebra operations to reduce computational complexity. $N_{p}$ is the number of sample points in a trajectory evaluation, $C_\text{dyn}$ and $C_\text{cost}$ are the stepwise cost of integrating the dynamics and costs, respectively. 
    $P$ is the per-trajectory cost of the SSP neural network defined by the number of parameters.}
    \label{fig:mpc_workflow}
\end{figure*}
 
Model predictive control (MPC) is a closed-loop control algorithm that plans trajectories through state spaces by optimizing the path integral through some value function, for example, a scalar field. Computing the path integral requires either sequential evaluation of the path function, which can be time-consuming, or using an evaluation function over the entire path, which may require considerable training data. We present a third option to reduce MPC path integral evaluation complexity: predicting vector embeddings of trajectories and exploiting the ability to ``comput[e] in superposition''~\citep{kleyko2021surveyI,kleyko2021surveyII} found in Vector Symbolic Algebras (VSAs).

VSAs are a family of dimensionality-preserving algebras over high-dimensional embeddings of categorical, discrete, and continuous data that can express representations of data structures and functions on those data structures~\citep{gayler2003vector,kleyko2021vector,abreu2024neuromorphic}.
An extension of VSAs, called spatial semantic pointers (SSPs), also permits the encoding of continuous variables \citep{plate1992holographic,komer2019neural,dumont2020accurate,frady2021computing}.
VSAs allow for the expression of data structures as high-dimensional vectors that provide useful features for learning algorithms and, through the use of pseudo-orthogonality, permit computing in superposition using linear maps.  They have been used previously to predict trajectories of dynamical systems~\citep{voelker2021simulating}. 


In this paper, we propose to exploit both the ability of VSAs to compute in superposition and approximate the path integral of a dynamical system through a scalar field with one linear operation. We also exploit the ability to readily predict dynamics from the useful inductive bias provided by the VSA embeddings to create a factorized representation that separates dynamics learning from value function embeddings. 


Multiple methods have been used to improve the efficiency of path integral evaluation in MPC. The simplest being the linearization of the dynamics \citep{berberich2022linearizedMPC}, reducing the optimization to a closed-form quadratic programming problem. This approach provides efficient computation, but the closed-loop performance can deteriorate due to approximation errors in the linearization. Similarly, avoiding evaluating the path integral altogether, explicit MPC \citep{bemporad2000explicitMPC} solves the optimization problem offline, using multi-parametric programming methods, generating a piecewise control policy over the state space. However, explicit MPC lacks robustness in the context of time-varying dynamics, where an online control law is needed.

Alternatively, one can improve efficiency by optimizing over compressed representations of command and state trajectories. Laguerre MPC \citep{wang2001laguerreMPC} optimizes the coefficients of an $n\text{th}$-order Laguerre representation, significantly improving the path integral evaluation time. Additionally, this was applied to the linearization technique as in El-Sayyah \emph{et al.} \citep{el-sayyah2022linearizedLagMPC} to generate a closed-form infinite-horizon controller with a similar structure to a Linear Quadratic Regulator (LQR) \citep{anderson1990optimal}. Similarly, Elnagar \emph{et al.} \citep{elnagar1995pseudospectralMPC} proposed work using Legendre-Gauss quadrature points to discretize path integrals in the time domain, further improving path integral evaluation complexity by compressing it to a summation over $n$ weighted points for an $n$-dimensional Legendre representation. Both of these techniques solve the path integral in a compressed space, but they both have slow dynamic constraint computation and need to know a complete model of the plant. Both of these problems were addressed by Damberger \emph{et al.}~\citep{damberger2025legendre}, by mapping nonlinear dynamics to a neural network and solving the optimization over the Legendre basis. Our work takes a similar approach, as the path integral is evaluated in the high-dimensional embedding space.

A complementary line of work linearizes dynamics by lifting them into a high-dimensional space of observable functions, drawing on Koopman operator theory \citep{koopman1931hamiltonian}.
In the Koopman framework, nonlinear dynamics can be expressed linearly, permitting efficient prediction and optimization \citep{brunton2022modern}.
Data-driven methods such as SINDy \citep{brunton2016discovering} identify sparse linear models in lifted coordinates directly from data.

Sampling methods roll out system dynamics through candidate trajectories and select them by cost.
Model predictive path integral control (MPPI) \citep{williams2017model, williams2017information} draws thousands of perturbed control sequences each step and aggregates them into an information-theoretic update, exploiting graphics processing unit (GPU) parallelism.
Cross-entropy method MPC, popularized for learned dynamics by probabilistic ensembles with trajectory sampling (PETS) \citep{chua2018deep}, iteratively refits a sampling distribution with no gradient information in the planning loop.

Mangalore \emph{et al.}~\citep{mangalore2025neuromorphic} map quadratic programming solvers onto spiking neural networks, achieving over two orders of magnitude reduction in energy relative to conventional solvers.
This approach accelerates the optimization step of MPC, but is limited to systems with convex and quadratic cost functions.
Our method is complementary to all the above: rather than accelerating the optimizer or parallelizing the time-domain rollout, we reformulate the representation into a single vector embedding so that both the dynamics prediction and cost integral reduce to fixed-size linear operations, supporting arbitrary cost functions.


The method described in this work consists of three major components: 1) an embedding of command and state trajectories, for a dynamical system modelled as $\dot{x} = f(x,u)$; 
2) a simple neural network that learns to predict a vector embedding of the system's trajectory from an initial state in response to a command sequence; 3) a linear map that transforms the vector embedding into an integrated path cost.

We argue that the proposed method provides an interesting middle ground between 1) a neural network that maps a current state and command sequence to a value (combining versus separating the neural network and linear map stages in \cref{fig:mpc_workflow}) and 2) a method that maps the current state and command sequence to a state trajectory that is then integrated through the value function. In 1), a monolithic network learns to combine specific dynamics and a value function. This network evaluates quickly, thanks to parallel hardware, but needs retraining if either the value function or the system dynamics changes. Training a neural network to evaluate entire trajectories may require a large number of example trajectories.

In 2), the dynamics model's forward simulation and value function are separate, so either can be replaced independently. This complicates the evaluation of the value function because each candidate requires sequential evaluation and one value-function query per time step, but allows checking feasibility and constraint violation at every step.
With a tile coding $\phi$ and a look-up-table value function $\mathbf{w}$, the path integral becomes a single inner product with the trajectory $\mathbf{w}^\top \sum_t \phi(x_t)$.
Replacing the tile coding with a kernel embedding turns this into an inner product in a Hilbert space.

Our approach combines both approaches: We propose a neural network that learns to predict state trajectories in a reproducing kernel Hilbert space embedding, at an approximation cost, and we fit an embedding of the value function which can be evaluated linearly in the dimensionality of the trajectory embedding. Because of this, our dynamics and value functions are separate and can be trained or modified separately, as needed. Because we predict state trajectories as VSA embeddings, trajectories can be subjected to algebraic analysis as needed, but only need a linear embedding of the value function (modulo dimensionality-induced noise constraints) to evaluate the trajectory, which can be easily parallelized and re-fit. Further, if desired, we can easily collapse our segregated network into a single monolithic network.

Figure \ref{fig:mpc_workflow} summarizes the difference between conventional MPC approaches and our contribution.
Conventional MPC first simulates and then integrates a set of trajectories before the best can be selected.
We (1) embed candidate trajectories in SSP space, (2) use a neural network to predict the SSP embedding of the resulting state trajectory in a single forward pass, and (3) evaluate the cost as a linear inner product. The benefits of this approach include:
\vspace{-0.2em}
\begin{enumerate}
    \item VSA trajectory embeddings retain explainability, the predicted representations can be analyzed algebraically to assess prediction quality and content.
    \item Path integral evaluation via superposition speeds up the execution of MPC algorithms relative to classical MPC.
    \item The factorization of the problem into learning the system dynamics and the mapping from predicted trajectories into the estimated value function allows for a modular approach to learning to interact with the environment.
\end{enumerate}
\vspace{-0.2em}
We demonstrate our method on two simulated tasks: 1) A swinging pendulum; and 2) a ground vehicle navigating an open area. We demonstrate the ability to change the embedded value function independently of the learned model dynamics, showing a $1.5$--$1.9\times$ speedup when running sequentially, and $4.0$--$7.3\times$ in parallel mode, relative to a conventional MPC model.
The learned SSP predictor performs worse than the classical optimum ($p < 0.001$), with effect sizes from Cohen's $d = 0.16$ (pendulum) to $d=1.08$ (navigation), but outperforms comparable learned predictors on both tasks ($p < 0.01$).
\vspace{-1em}
\section{Background}

\subsection{Model Predictive Control}

The main goal of MPC is to find the optimal control trajectory $u$ to minimize the cost function
\begin{equation}
    \displaystyle \argmin_u \int^{N_p-1}_{0}V(x,u)dt,
\label{eq:MPC_formulation}
\end{equation}
\vspace{-1em}
\begin{eqnarray}
    \text{subject to} \qquad \dot{x} &=& f(x,u) \nonumber\\
    x(0)&=&x_0 \nonumber\\
    S(x,u) &\leq& 0 \nonumber \\
    x_k\in X&,&u_k \in U \nonumber
\end{eqnarray}
Here, $x_0$ is the initial state acting on the state variable $x$, $S(x,u)$ is a set of constraints, and $f(x,u)$ is the dynamic constraint acting on the system. $X$ and $U$ are the sets of feasible states in which $x$ and $u$ must reside. The cost function $V$ is typically in the form of
\begin{equation}
    V(x,u)=(x-x_{r})^TQ(x-x_{r})+u^TRu,
    \label{eq:generic_cost_func}
\end{equation}
where $Q$ and $R$ denote state-cost and control-cost respectively and $x_r$ is the reference trajectory.
Optimizing \cref{eq:MPC_formulation} then becomes a matter of minimizing the energy content of the state error ($x - x_r$) and control trajectory $u$. Common approaches to solving the optimization defined in \cref{eq:MPC_formulation} are the use of gradient-based techniques such as Sequential Least Squares Quadratic Programming \citep[SLSQP;][]{kraft1988software}. This general formulation can be costly as each step in the optimization requires an evaluation of the constraints, dynamics, and cost function. 

While MPC has typically been used to track a reference trajectory, arbitrary costs can be used in the objective function, such as costs accounting for terrain-induced deviations~\citep{kelly2007terrain,damm2023terrain} or utility functions shaped to specific tasks that require no reference trajectory~\citep{howard2006trajectory,lenz2015deepmpc}.  
We therefore consider the MPC problem where $V(x,u)$ captures arbitrary costs over the state space, including abstract concepts, like planning for information gain~\citep[\emph{e.g.},][]{prentice2009belief,thompson2008intelligent,candela2017planetary}.  

\subsection{Vector Symbolic Algebras}

Vector symbolic algebras (VSAs; originally, `architectures'~\citep{gayler2003vector}) are a family of dimensionality-preserving algebras over high-dimensional, pseudo-orthogonal vectors. VSAs were developed to unify symbolic reasoning and neural networks through algebraic definitions of high-level neural computation. VSAs and their applications are extensively surveyed by \citet{kleyko2021surveyI, kleyko2021surveyII}, and \citet{schlegel2022comparison}, but we give a brief introduction below.

To generate a vector embedding of a random symbol, $s$, we generate a random vector using the encoding $ \phi(s) = \mathcal{F}^{-1}\left\{\mathrm{e}^{i\mathbf{a}_{s}}\right\}$,
where $\mathbf{a}_{s} \in \mathbb{R}^{D}$ and $(a_{s,i}) \sim \mathcal{U}[-\pi,\pi]$, $\mathcal{F}^{-1}$ is the inverse Fourier transform, and $\mathcal{U}$ is the uniform distribution. To ensure the vector $\phi(s)$ is real-valued, we enforce conjugate symmetry on $\mathbf{a}_{s}$. As more discrete concepts, $s \in \mathcal{S}$, are represented in the system, we sample new $\mathbf{a}_{s}$ vectors.

To encode real-valued data, $\mathbf{x} \in \mathcal{X} \subseteq \mathbb{R}^{m}$, we use \emph{fractional binding}~\citep{komer2019neural} or \emph{fractional power encoding}~\citep{frady2021computing}, defined:
\begin{equation}
\phi_\mathcal{X}(\mathbf{x}) = \mathcal{F}^{-1}\left\{\mathrm{e}^{iA_\mathcal{X}\mathbf{x}}\right\},
\end{equation}
where $A_\mathcal{X} \in \mathbb{R}^{d\times m}$ is a phase matrix whose elements are sampled randomly and have conjugate symmetry enforced along its columns. The distribution generating the elements of $A_\mathcal{X}$ controls the similarity function induced by the dot product between fractionally bound points~\citep{rahimi2007random,frady2021computing}.  The matrix $A_\mathcal{X}$ can also be structured to induce specific similarity patterns, like the hexagonal similarity patterns found in place and grid cells in the entorhinal cortex and hippocampus~\citep{komer2019neural,dumont2020accurate}. We refer to the vector embeddings of continuous data as Spatial Semantic Pointers (SSPs) after~\citet{komer2019neural}.

VSAs permit reasoning over these high-dimensional vectors using a small set of operators, including similarity, bundling, and binding.
\emph{Similarity}, denoted $\phi\cdot\psi$, is implemented by the vector dot product and measures how similar two vectors are.
\emph{Bundling}, denoted $\phi + \psi$, is implemented using vector addition. Bundling produces a new vector that retains similarity to its constituent elements, conceptually constructing vectors that represent sets.
\emph{Binding}, denoted $\phi \otimes \psi$, constructs new vectors that represent conjunctions of concepts, but that are dissimilar to their constituent elements. Binding also has an approximate inverse object, denoted $\phi^{-1}$, such that $(\phi\otimes\psi)\otimes\phi^{-1} \approx \psi$. Binding with the inverse object is referred to as \emph{unbinding}, denoted $\mathbf{v}\oslash\phi = \mathbf{v}\otimes \phi^{-1}$.
Binding also has an important distributive interpretation when applied to embeddings of continuous values: for two vectors embedded with the same phase matrix, $A_\mathcal{X}$, binding and unbinding result in adding and subtracting the embedded values, respectively:
\begin{align}
    \phi_\mathcal{X}(\mathbf{x})\otimes\phi_\mathcal{X}(\mathbf{x}')&=\phi_\mathcal{X}(\mathbf{x}+\mathbf{x}'), \nonumber \\
    \phi_\mathcal{X}(\mathbf{x})\oslash\phi_\mathcal{X}(\mathbf{x}') &= \phi_\mathcal{X}(\mathbf{x}-\mathbf{x}').
\end{align}
Together, these methods provide a powerful framework for describing computation in the brain that can be directly mapped to computation in populations of spiking neurons~\citep{eliasmith2013build}.


\section{Methods}

\subsection{Generating Trajectories}
Trajectories are functions that map a time index, $t \in \mathbb{R}_{+}$ to a state, $\mathbf{x}(t) \in \mathbb{R}^{m}$. To generate trajectories, we control the system with a control trajectory, $u(t)$. In order to train a neural network that predicts a system's state in response to $u(t)$, we need to input a trajectory representation to the network. In this work, we represent control trajectories using cubic splines with $k \in \mathbb{N}$ knot points. The output state trajectories are represented using VSA embeddings, described below.


\subsection{VSA Embeddings and Trajectories}

\begin{figure}
    \centering
    \includegraphics[width=\linewidth]{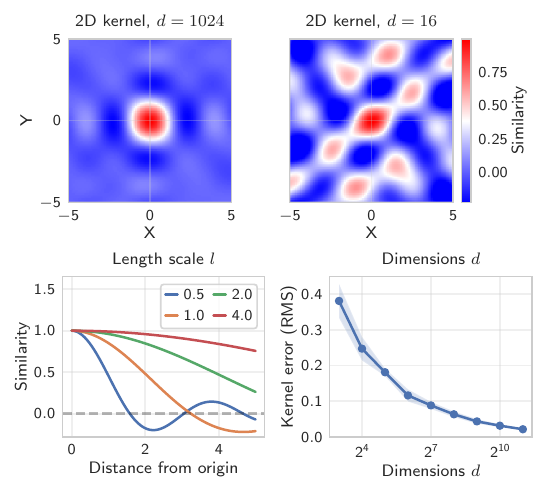}
    \caption{The sinc SSP kernel and hyperparameter impact.
    Top: neighboring similarity in a 2-dimensional SSP kernel with $D=1024$ (left) and $D=16$ (right) dimensions.
    Bottom left: impact of the length scale on the neighboring similarity.
    Bottom right: kernel root mean squared (RMS) error relative to a high-dimensional kernel ($D = 2^{13}$, over 8 random spaces).
}
    \label{fig:ssp_kernel}
\end{figure}

SSPs~\citep{komer2019neural,dumont2020accurate} are a special case of VSA embeddings that perform binding operations in the Fourier domain to represent continuous data. SSPs are restricted to \emph{unitary} vectors, \emph{i.e.}, vectors whose Fourier components all have unit modulus.  We use these to represent real-valued data and denote such an embedding as $\phi_\mathcal{X}(\mathbf{x})$ for the spatial domain, or $\phi_\mathcal{T}(t)$ for time. 
Figure \ref{fig:ssp_kernel} shows the sinc kernel function induced by the dot product between these representations.
The figure also illustrates two important parameters for SSPs: a scaling factor for the kernel (bottom left) and the number of dimensions (bottom right). 
We represent both space and time simultaneously using the binding operation: $\phi(t,\mathbf{x}) = \phi_\mathcal{T}(t) \otimes \phi_\mathcal{X}(\mathbf{x})$.
%

We use these representations to embed a trajectory through a state space, $\mathcal{X}$, denoted $\bar{\mathbf{x}} = \{\mathbf{x}(t) \mid \forall t \in \mathcal{T}\}$.
We represent a sampled version $\varsigma$ of the trajectory using SSPs as follows:
\begin{equation} \label{eq:ssp_trajectory}
    \varsigma(\bar{\mathbf{x}}) = \sum_{k=1}^{N_p}\phi\left(t_{i} + k\Delta t, \mathbf{x}(t_{i}+k\Delta t)\right),\; \mathrm{where}\; \Delta t = \frac{t_{f}-t_{i}}{N_p},
\end{equation}
where $N_p$ is the number of steps sampled from the trajectory, and $f$ and $i$ are temporal indices indicating the final and initial time points, respectively. $k$ indexes the sample number in the time-sampled trajectory.
This, in turn, yields a vector embedding of the trajectory, $\varsigma(\bar{\mathbf{x}})$, as a discrete approximation to the full integral, $\varsigma(\bar{\mathbf{x}}) \approx \int_{t=0}^{T}\phi(t,\mathbf{x}(t))dt$,
%
%
which we use as a feature space for algorithms, defined below.

\subsection{Estimating the Value Function from SSP Trajectories}

We learn a simple linear mapping to embed our value function in the space defined by trajectories.  More specifically, we learn a mapping from SSP embeddings of locations and time to the value of the path integral of the proposed trajectory, $\mathbf{x}(t)$, through the scalar field, $V(\mathbf{x})$. 

The learning problem can be defined as finding a weight vector (matrix for multivariable functions), $\mathbf{w}$, that minimizes the least squares problem ${\|V(\mathbf{x},t) - \mathbf{w}\cdot \phi(t, \mathbf{x})\|_{2}^{2}\ \forall \; \mathbf{x} \in \mathcal{X}}, t \in [0, T]$.  For static value maps, we can rewrite the minimization problem as:
\begin{equation} \label{eq:value_map_minimization}
    \mathbf{w}_{V} = \arg\min \left(\, \|V(\mathbf{x}) - \mathbf{w}\cdot \phi(t,\mathbf{x})\|_{2}^{2} + \alpha \|w\|^2_2 \,\right)
\end{equation}
In practice, we solve for $\mathbf{w}_\mathrm{V}$ using a least-squares minimization and a high-resolution sampling of the value function $V$. 
We add a ridge penalty as a regression term with $\alpha = 0.01$.
We solve the minimization offline, before operation.

To evaluate the path integral of a trajectory, $\varsigma(\bar{\mathbf{x}})$, we exploit the ability to ``compute in superposition'' found in VSAs to evaluate the entire trajectory:
\begin{align} 
    \mathbf{w}_V \cdot \varsigma(\bar{\mathbf{x}}) &= \sum_{k=1}^{N_p}\mathbf{w}_{V}\cdot\phi(t_{k},\mathbf{x}_{k}) \label{eq:ssp_cost} \\
    &\approx \sum_{k=1}^{N_p} V(\mathbf{x}_{k}, t_{k}). \label{eq:ssp_path_integral}
\end{align}
If the approximation holds, it effectively linearizes the problem of determining the cost of a given trajectory.


\subsection{Predicting State Trajectories}

To determine how the system will respond to commands, we train a neural network to predict the future trajectory, $x(t),\; t \in [t_{i},t_{f}]$, where $t_{i}$ is the initial time and $t_{f} = t_{i} + \Delta T$ is the time at the end of the prediction horizon, $\Delta T$.  As input to this network, we provide the current state, $x(t_{i})$, and the vector embedding of the command trajectory $\mathbf{c} \in \mathbb{R}^n$ that defines a command sequence $u(t),\; t \in [t_{i},t_{f}]$:
\begin{equation} \label{eq:network_prediction}
    \hat{\varsigma}_\mathbf{c}(\bar{\mathbf{x}}) = \text{NN}(x_0,\mathbf{c}).
\end{equation}

In this work, we used a neural network with two hidden layers of 1024 ReLU units, each followed by batch normalization, trained with the Adam optimizer \citep{Kingma_Ba_2017} for 1000 epochs with a learning rate of $10^{-3}$.
We train on randomly generated datasets of $10^5$ data points per task that combine states, sampled from a uniform distribution, and control knots, sampled uniformly within the controller's command range, to generate sufficiently varied predictions. 20\% of the data is withheld from training and used for testing.

The network is trained on two penalties between the SSP-encoded trajectory $\varsigma_\mathbf{c}(\bar{\mathbf{x}})$ \eqref{eq:ssp_trajectory} and the network prediction $\hat{\varsigma}_{\mathbf{c}}(\bar{\mathbf{x}})$, a frequency-weighted distance and a cosine distance.
The distance penalty is taken over the Fourier spectrum of the prediction error and weights each component by a decaying function of its spatial frequency over its $D$ components
\begin{equation}
    \epsilon_{\rm dist}\! =\! \frac{\sum_{j=1}^D \kappa_j \bigl|\mathcal{F}\bigl(\hat{\varsigma}_{\mathbf{c}}(\bar{\mathbf{x}}) - \varsigma_\mathbf{c}(\bar{\mathbf{x}})\bigr)_j\bigr|^2}{\sum_{l=1}^D \kappa_l}
\end{equation}
where $\mathcal{F}$ is the discrete Fourier transform and $\mathbf{k}_j$, the $j$th row of the phase matrix $A_\mathcal{X}$, is the spatial frequency of component $j$ in units of the length scale; the weight $\kappa_j = (1 + |\mathbf{k}_j|^2)^{-2}$ penalizes errors in the low-frequency components more heavily, because the readout of a smooth value map depends mostly on them.
The normalization term ensures that $\epsilon_{\rm dist}$ reduces to the squared error norm when the weights are uniformly 1.
The cosine penalty
\begin{equation}
    \epsilon_{\rm cos} = 1 - \cos\angle(\hat{\varsigma}_{\mathbf{c}}(\bar{\mathbf{x}}), \varsigma_\mathbf{c}(\bar{\mathbf{x}}))
\end{equation}
keeps the direction of the prediction accurate while $\epsilon_{\rm dist}$ fixes its magnitude; without it, the network collapses to a constant prediction.
To enforce well-conditioned predictions for arbitrary trajectories, we further add a perturbation penalty, penalizing the network for reacting too strongly to small perturbations in the command trajectory.
Given an existing command trajectory determined by the trajectory parameters $\mathbf{c}$, we add normally distributed noise $\mathbf{c}' = \mathbf{c} + \mathcal{N}(0, 1)$.
We then calculate the MSE between the predictions $\hat{\varsigma}_{\mathbf{c}}(\bar{\mathbf{x}})$ and $\hat{\varsigma}_{\mathbf{c}'}(\bar{\mathbf{x}})$, normalized by the relative change.
Combined with the prediction penalties above, we get the loss
\begin{align} \label{eq:network_penalty}
    \underbrace{\tfrac{1}{2} \epsilon_{\rm dist} + \tfrac{1}{2}\epsilon_{\rm cos}}_{\rm Prediction\ penalty} +
    \underbrace{\mathbb{E} \left[ \frac{{\rm MSE}\left(\hat{\varsigma}_{\mathbf{c}}(\bar{\mathbf{x}}), \hat{\varsigma}_{\mathbf{c}'}(\bar{\mathbf{x}})\right)}{\|\mathbf{c}' - \mathbf{c}\| / \|\mathbf{c}\|} \right]}_{\rm Perturbation\ penalty}.
\end{align}


\subsection{Computational Structure}
\label{computational_complexity}
We consider the complexity of a single receding-horizon step, comparing a sampling-based approach for time-domain and SSP-domain MPC.
For each method, we compare the total number of operations and the number of operations that must be computed sequentially.
In both methods, the $T$ candidate trajectories are independent and can be evaluated in parallel.

\paragraph{Time Domain Analysis}
We start with the time domain analysis.
We define $C_\mathrm{dyn}$ as the complexity of integrating the dynamics over one discrete step and $C_\mathrm{cost}$ as the complexity of evaluating the cost of one discrete step. 
For a prediction window of length $N_p$, predicting the trajectory requires $O(N_p C_\mathrm{dyn})$ operations, and evaluating the cost $J = \sum_{t=1}^{N_p}V(\mathbf x_t)$ of the predicted trajectory requires $O(N_pC_\mathrm{cost})$. 
The total complexity over $T$ candidate trajectories is
\begin{equation}
    C_\mathrm{time} = O\big(N_p(C_\mathrm{dyn}+C_\mathrm{cost})T\big).
\end{equation}
We note that each state depends on the previous state, so integration is restricted to sequential computation.
We can parallelize over candidate trajectories, but this does not remove the sequential part of the integration.

\paragraph{SSP Domain Analysis}

We now consider the computational complexity of SSP-based MPC.
We encode the control trajectory as a vector $\mathbf c \in \mathbb R^n$ and pass it through a neural network that predicts the SSP embedding of the state trajectory, $\hat \varsigma \in \mathbb R^D$, where $D$ is the SSP dimension.
For a network with $L$ layers, hidden layer width $H$, nonlinear activation $\sigma(\cdot)$, and weights $W_i$, the forward mapping is
\begin{equation}
    \hat \varsigma = W_L \sigma\big(W_{L-1}\cdots\sigma(W_1 \mathbf c)\big)
\end{equation}
which requires $O\big(P)$ operations, where $P = nH + (L-2)H^2+DH$ is the number of network parameters.
The cost is evaluated as an inner product, which requires $O(D)$ operations.
The total complexity over $T$ candidates is
\begin{equation}
    C_\mathrm{SSP} = O\big(PT\big).
\end{equation}
Unlike the time domain, the number of sequential operations is set by the number of layers $L$ rather than $N_p$.

\paragraph{Comparison of Scaling}


The time domain scales linearly with $N_p$ in both total operations and sequential steps, whereas the SSP domain does not depend on $N_p$.
Evaluated in parallel, the time domain requires $N_p$ sequential steps, while the SSP domain requires $L$.
Batching across candidates removes the loop over $T$, but not the loop over $N_p$.

A second distinction is the cost function.
In the time domain, $V$ is evaluated at states through the prediction window.
In the SSP domain, the cost is linear in $\hat\varsigma$, and the weight vector $\mathbf{w}_V$ depends only on $V$, not on the dynamics.
Therefore, a new cost map only requires refitting $\mathbf{w}_V$ without retraining the network.
We note that the end-to-end MPC optimization remains nonconvex and does not benefit from this linearity.

\section{Results}
\label{sec:results}
\begin{figure}
    \centering
    \includegraphics[width=\linewidth]{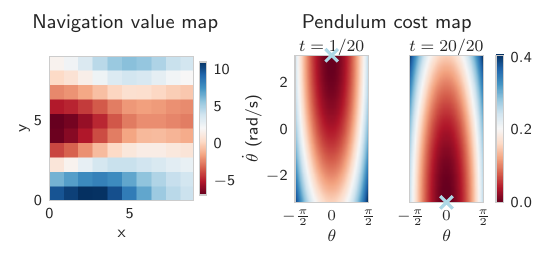}
    \vspace{-0.3em}
    \caption{Example constant value map for the navigation task and cost maps through a 20-step pendulum trajectory.
    The pendulum penalty changes over time as the pendulum moves.}
    \label{fig:value_map_comparison}
    \vspace{-0.7em}
\end{figure}

We consider two control tasks: a controlled pendulum and navigating a skid-steered vehicle.
The navigation task seeks to optimize the path integral through a given scalar field, whereas the pendulum seeks to penalize deviations from a reference trajectory.
Crucially, the penalty changes over time for the pendulum task, as shown in Figure \ref{fig:value_map_comparison}.

The pendulum state space consists of a tuple of $[\theta, \dot{\theta}]$, while the navigation is determined by a triple of $[x, y, \theta]$, where $\theta$ is the yaw of the vehicle.
The network receives the full state as input, but the trajectory embedding \eqref{eq:ssp_trajectory} only relies on the quantities read by the value function: $[\theta, \dot{\theta}]$ for the pendulum and $[x, y]$ for the navigation.
Note that the yaw ($\theta$) appears through the dynamics which the network must learn.
Both tasks use a 3\,s horizon sampled at $N_p=20$ Euler steps, resampling control splines with 10 (pendulum) and 5 (navigation) knots, and $D=1024$.
The navigation value map is a $10\times10$ grid.
All timings were taken on an NVIDIA RTX 4090 GPU and an AMD Threadripper PRO 5965WX CPU, and $p$-values are from paired $t$-tests over 100 trials.

\subsection{SSP cost prediction}

\begin{figure}[htp]
    \centering
    \includegraphics[width=\linewidth]{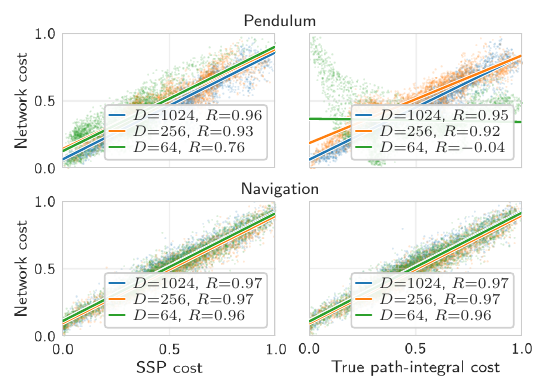}
    \caption{Pearson's $R$ between the network's cost prediction and the SSP cost of the true trajectory (left) as well as the true path integral (right), on the held-out test set at three different embedding dimensions $D$. The left column isolates the network's error and the right column adds the error of the linear cost evaluation, normalized to $[0, 1]$.}
    \label{fig:correlation}
    \vspace{-0.5em}
\end{figure}

To determine the quality of the VSA cost function in \cref{eq:ssp_path_integral}, we explore the correlation between the neural network predictions $\hat{\varsigma}(\bar{\mathbf{x}})$ \cref{eq:network_prediction} and the VSA computation $\mathbf{w} \cdot \varsigma(\bar{\mathbf{x}})$ \cref{eq:ssp_cost} on the held-out test set and find high correlations for both: Pearson's R is 0.96 and 0.97 for the pendulum and navigation tasks, respectively.
We additionally compare the network predictions to the ground truth, found by evaluating the entire path integral, and find Pearson's R values of 0.96 (pendulum) and 0.97 (navigation).
The two comparisons separate the network's error from that of the ridge-fitted cost evaluation: in the left column of \cref{fig:correlation}, the same evaluation is applied to the prediction and the exact encoding, whereas the right column compares against the true path integral and includes the evaluation error.
The linear cost evaluation fails at $D=64$ in the pendulum task because the low-dimensional SSP can no longer represent the value map.

\subsection{Predictive control}
\begin{figure}
    \centering
    \includegraphics[width=\linewidth]{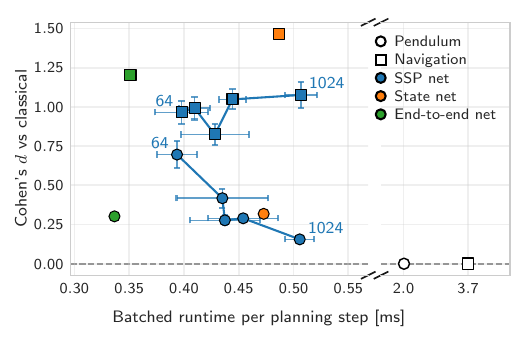}
    \caption{Candidate quality against runtime for the four pipelines (see \cref{tab:runtime}).
    The effect size (Cohen's $d$) of the chosen candidate's cost compared to the classical approach across 100 trials, plotted against batched runtime per planning step.
    The SSP models vary by embedding dimension (64 to 1024).
    All effect sizes are significant at $p < 0.001$.}
    \label{fig:comparison}
    \vspace{-1em}
\end{figure}

Based on predicted costs, we can perform the planning step of an MPC algorithm based on randomly sampled trajectories, following Figure \ref{fig:mpc_workflow}.
Closing the loop then amounts to repeating this step from the measured state.
Specifically, we 1) generate 3000 random control trajectories, 2) predict their SSP embeddings with the network in one forward pass, 3) evaluate their cost via the linear inner product, and 4) pick the best.
Figure \ref{fig:comparison} shows candidate quality against runtime for four pipelines: a full forward simulation of the path trajectory \cref{eq:MPC_formulation}, our SSP-based approach \cref{eq:ssp_cost} (network-predicted SSP embedding and a linear cost evaluation), and two network baselines with the same architectures and training data: one predicting the state trajectory followed by the numerical path integral (state net) and one monolithic predictor mapping the control trajectory directly to its cost (end-to-end net).

We measure the statistical effect size with Cohen's $d$ \cite{cohen1988statistical} (typical effect size thresholds: 0.2 - small, 0.5 - medium, 0.8 - large; larger is worse) over 100 trials.
All three learned predictors pick worse candidates than the classical approach, with the SSP net outperforming the others at $D=1024$.
On the pendulum, the effect is negligible (0.16 at $D=1024$), but larger on the harder navigation task ($d=1.08$ at $D=1024$) where the state space is bigger.
We conjecture that the SSP net leads because the weighting of the slower harmonics of the embedding, \eqref{eq:network_penalty}, is better suited to the tested value functions.

\Cref{fig:mpc-sampled} shows the effect on the navigation task: end positions are more scattered for the SSP approach in the two examples, but both methods have a clear preference for higher-valued regions.
The figure also highlights that the model still produces useful trajectories, even when the value function embedding is swapped out.

\begin{figure}
    \centering
    \includegraphics[width=\linewidth]{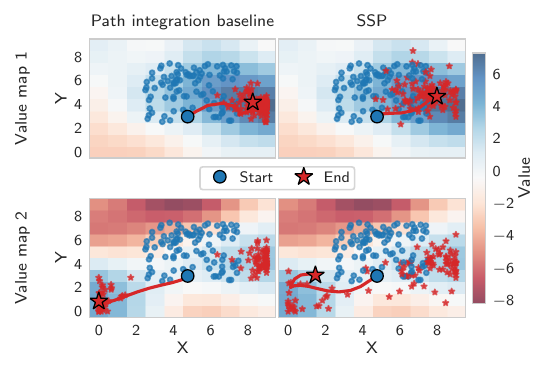}
    \vspace{-2em}
    \caption{Two randomly generated value maps (rows) for the navigation task.
    100 start and end positions are shown and a single trajectory is highlighted (outlined star).
    Each trajectory is chosen out of 3000 by either forward simulated (left) or SSP-based (right) cost evaluations.
    The SSP-MPC algorithms are identical apart from the value function embedding.
    }
    \label{fig:mpc-sampled}
    \vspace{-1em}
\end{figure}

We further compared the runtime between the baseline and SSP approaches (\cref{fig:comparison} and \cref{tab:runtime}).
We evaluate sequential and parallel (batched) modes across 3000 candidates for the three stages: control generation, simulation, and evaluation (see \cref{fig:mpc_workflow}), using 1024 SSP dimensions in the SSP net.
The sequential mode processes candidate trajectories one after the other, while the batched mode processes all candidates in parallel.
Control generation in the batched mode takes less than 0.25\,ms and is therefore not listed.
All three non-classical methods are faster than the classical pipeline, and the end-to-end network, with a single scalar output, is fastest.
In batched mode, the difference lies mainly in the simulate stage, measuring $N_p$ Euler stages against a single network pass, which aligns with the complexity analysis in \cref{computational_complexity}.
Compared to the classical sequential approach, our SSP net is 1.5--1.9$\times$ faster and 4.0--7.3$\times$ faster when run in parallel.

\begin{table}
    \centering
    \caption{Runtime per planning step in ms (mean $\pm$ std over 100 trials with 3000 candidates, 20 time steps). Total time includes control trajectory generation.
    Sequential: one candidate at a time. Batched: all candidates in one pass, split by stage.
    Speedup: ratio to the classical pipeline in the same mode, sequential\,/\,batched.}
    \label{tab:runtime}
    {\footnotesize\setlength{\tabcolsep}{3pt}\begin{tabular}{lrrrrr}
\toprule
Method & Sequential & \multicolumn{3}{c}{Batched} & Speedup \\
\cmidrule(lr){2-2}\cmidrule(lr){3-5}
& Total & Simulate & Evaluate & Total & seq\,/\,batch \\
\midrule
\multicolumn{6}{l}{\textit{Pendulum}} \\
Classical & 868 {\scriptsize$\pm$7} & 1.81 {\scriptsize$\pm$0.02} & 0.12 {\scriptsize$\pm$0.01} & 2.01 {\scriptsize$\pm$0.03} & 1.0\,/\,1.0$\times$ \\
SSP net & 569 {\scriptsize$\pm$11} & 0.45 {\scriptsize$\pm$0.01} & 0.04 {\scriptsize$\pm$0.00} & 0.51 {\scriptsize$\pm$0.01} & 1.5\,/\,4.0$\times$ \\
State net & 579 {\scriptsize$\pm$9} & 0.33 {\scriptsize$\pm$0.02} & 0.12 {\scriptsize$\pm$0.01} & 0.47 {\scriptsize$\pm$0.03} & 1.5\,/\,4.3$\times$ \\
End-to-end net & 411 {\scriptsize$\pm$4} & 0.31 {\scriptsize$\pm$0.00} & -- & 0.33 {\scriptsize$\pm$0.00} & 2.1\,/\,6.0$\times$ \\
\midrule
\multicolumn{6}{l}{\textit{Navigation}} \\
Classical & 1131 {\scriptsize$\pm$9} & 3.45 {\scriptsize$\pm$0.14} & 0.12 {\scriptsize$\pm$0.03} & 3.69 {\scriptsize$\pm$0.18} & 1.0\,/\,1.0$\times$ \\
SSP net & 580 {\scriptsize$\pm$13} & 0.45 {\scriptsize$\pm$0.01} & 0.04 {\scriptsize$\pm$0.00} & 0.51 {\scriptsize$\pm$0.01} & 1.9\,/\,7.3$\times$ \\
State net & 463 {\scriptsize$\pm$7} & 0.35 {\scriptsize$\pm$0.04} & 0.12 {\scriptsize$\pm$0.01} & 0.49 {\scriptsize$\pm$0.05} & 2.4\,/\,7.6$\times$ \\
End-to-end net & 408 {\scriptsize$\pm$7} & 0.33 {\scriptsize$\pm$0.02} & -- & 0.34 {\scriptsize$\pm$0.02} & 2.8\,/\,10.5$\times$ \\
\bottomrule
\end{tabular}
}
\end{table}

\subsection{SSP hyperparameters}

\begin{figure}
\vspace{-0.4em}
    \centering
    \includegraphics[width=1\linewidth]{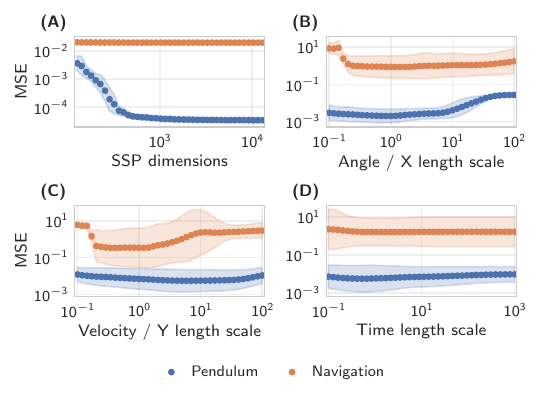}
    \caption{Cost prediction accuracy for different SSP hyperparameters in the two tasks as the MSE between the SSP and true path-integral cost over 100 random control trajectories.
    (A) MSE against the number of SSP dimensions. Mean and standard deviation are calculated over 20 random spaces.
    (B)--(D) MSE against the SSP length scale of angle/X, velocity/Y and time. Mean and one standard deviation are calculated over 1,600 combinations of the other two length scales.
    }
    \label{fig:grid_search}
    \vspace{-1em}
\end{figure}

Finally, we wish to study the ability of the SSPs to approximate the path integral \cref{eq:ssp_path_integral} under varying SSP dimensions and length scales.
The choice of SSP hyperparameters dramatically impacts the kernel (see Figure \ref{fig:ssp_kernel}), and the outcome of the results.
By performing an extensive grid search over the parameter space, we explore the impact of the hyperparameter choices on the quality of the cost predictions.
Figure \ref{fig:grid_search} (A) scans the number of SSP dimensions and measures the MSE relative to the actual cost from the path integral.
For the pendulum, the error decreases with the number of dimensions, as the expressivity of the SSP space grows.
For navigation, the error does not change because it is dominated by the discretization of the value map.
The path integral rounds off to whole cells, while the SSP cost evaluation interpolates smoothly between them.
Panels \ref{fig:grid_search} (B)--(D) display a grid search over the three length scales of the SSP encoding.
For the pendulum tasks, the dimensions encode angle, angular velocity, and time.
For the navigation tasks, x, y, and time. 
The y-axis averages the MSE across all settings of the other two length scales (1,600 configurations).
Both the large changes in the mean and the large variances reinforce the importance of adopting appropriate length scales: the harmonics inherent to SSPs require careful matching to the problem dynamics.

\vspace{-0.2em}
\section{Discussion}
\vspace{-0.1em}

We presented a method for expressing the optimization loop of MPC using vector symbolic algebras--approximating the trajectory evaluation as a linear operator--and tested it on two different simulated systems.
Compared to a classical forward simulation MPC, we reduce runtime required to identify the best sampled trajectories by $1.5$--$1.9\times$ when evaluating sequentially, and by $4.0$--$7.3\times$ when exploiting batching methods and parallel hardware.
The quality of the predictions fall short of the classical path (Cohen's $d=0.16$ for pendulum, $1.08$ for navigation), but outperform neural networks trained to replace the classical MPC components.

Several open questions remain.
\paragraph{Learning the reward structure}
Agents might not have access to prior knowledge about the reward structure, or they may want to adapt their reward structure in response to interactions with the world. An important next step is to learn the embedding of the value map online, possibly in combination with sample-efficient learning algorithms~\citep{furlong2026compositional}.
\paragraph{Hyperparameter sensitivity}
Unsurprisingly, the algorithm is sensitive to hyperparameters, specifically the length scale parameter of the SSP embedding.
It is known that increased dimensionality of the SSP embedding will reduce the approximation error of the kernel induced under the dot product, but selecting a length scale parameter \emph{a priori} is more challenging. Adapting the length scale online will improve the robustness of the algorithm, but it would also require re-fitting the embedding of the value map.

\paragraph{Imperfect control}
We assumed perfect control, which is an unreasonable expectation of physical robots. The VSA embeddings we use have well-understood probabilistic interpretations~\citep{furlong2023modelling} and it is a point of future work to use our model to predict vector embeddings of distributions over trajectories, instead of just single trajectories.

\paragraph{Stability analysis}
A complete stability analysis requires a reformulation since the constraint enforcement follows a different representation than standard MPC methods. In order to derive formal stability proofs, one would need to determine enforceable Lyapunov terminal constraints that account for the high-dimensional representation and the approximations in the proposed system.
The structure VSA brings to high-dimensional embeddings ties to the theory of Koopman operators, which may give a suitable inductive bias for that analysis.

\paragraph{Trajectory constraints}
A significant strength of classical MPC lies in its ability to incorporate constraints on state and control trajectories, enabling receding horizon performance while guaranteeing operating regions and stability.
When replacing the time-domain trajectories with high-dimensional embeddings of state and control we omit constraints on the trajectory. However, the same technique that we applied to assessing trajectories' value can be applied to constraints limiting control effort. Since individual time steps are explicitly represented in the high-dimensional vector space, computing the constraint violation costs should be achievable through a linear map. Applied in superposition, we would be computing the integral of constraint violations across the trajectory, which may require slightly different interpretations. Similarly, the representation we proposed is eminently compatible with control barrier functions, admitting formulations of control algorithms that respect control barriers.
Constraints on functions of the trajectory, \emph{e.g.}, a maximum velocity, are harder. 
The prediction model could be trained to predict derivatives of the state trajectory in superposition with the trajectory itself, at the price of more SSP dimensions.

Finally, the approximation quality depends on the vector embedding dimension and the size of the neural network that predict the system's dynamics.
Increasing either improves accuracy but also increases the computation time, which hardware that parallelizes the computation, \emph{i.e.}, neuromorphic chips, can offset.
This trade-off becomes important when engineering efficiency, rather than explainability or neuromorphic compatibility, takes priority.

\section{Conclusion}

We have shown that the MPC inner-loop---trajectory prediction and cost evaluation---can be expressed within a vector symbolic algebra (VSA) framework.
The algebraic structure of VSAs provides interpretable and modular representations 
that provide a coherent, unified framework for understanding spatio-temporal cognition around planning and control and that naturally map onto neuromorphic hardware.
We believe this is the first formulation of MPC in a VSA framework.


Replacing forward simulation with a neural network prediction of an SSP trajectory embedding, and the path integral evaluation with a single inner product, gives a $1.5$--$1.9\times$ speedup sequentially and $4.0$--$7.3\times$ speedup batched over forward simulation.
Despite the decoupling of the trajectory prediction and cost evaluation, the SSP approach chose better candidates than the two neural network baselines.

Our work is a step towards fully expressing combined feedback and feedforward control within neurosymbolic frameworks that are efficient, interpretable, and compatible with the computation that neuromorphic hardware affords. 



\bibliographystyle{IEEEtranN}
\bibliography{references}

@inproceedings{gayler2003vector,
title={Vector symbolic architectures answer {Jackendoff’s} challenges for cognitive neuroscience},
  author={Gayler, Ross W},
  booktitle={Proceedings of the Joint International Conference on Cognitive Science (ICCS/ASCS’03)},
  pages={133–138},
  year={2003},
  organization={The University of New South Wales}
}

@article{Kingma_Ba_2017, title={Adam: A Method for Stochastic Optimization}, url={http://arxiv.org/abs/1412.6980}, DOI={10.48550/arXiv.1412.6980}, abstractNote={We introduce Adam, an algorithm for first-order gradient-based optimization of stochastic objective functions, based on adaptive estimates of lower-order moments. The method is straightforward to implement, is computationally efficient, has little memory requirements, is invariant to diagonal rescaling of the gradients, and is well suited for problems that are large in terms of data and/or parameters. The method is also appropriate for non-stationary objectives and problems with very noisy and/or sparse gradients. The hyper-parameters have intuitive interpretations and typically require little tuning. Some connections to related algorithms, on which Adam was inspired, are discussed. We also analyze the theoretical convergence properties of the algorithm and provide a regret bound on the convergence rate that is comparable to the best known results under the online convex optimization framework. Empirical results demonstrate that Adam works well in practice and compares favorably to other stochastic optimization methods. Finally, we discuss AdaMax, a variant of Adam based on the infinity norm.}, note={arXiv:1412.6980 [cs]}, number={arXiv:1412.6980}, publisher={arXiv}, author={Kingma, Diederik P. and Ba, Jimmy}, year={2017}, month=jan, journal={arXiv} }

@article{komer2019neural,
  title = {A Neural Representation of Continuous Space Using Fractional Binding},
  author = {Komer, Brent and Stewart, Terrence C. and Voelker, Aaron R. and Eliasmith, Chris},
  year = 2019,
  journal = {Proceedings of the Annual Meeting of the Cognitive Science Society},
  volume = {41},
  number = {0}
}

@book{eliasmith2013build,
  title={How to build a brain: A neural architecture for biological cognition},
  author={Eliasmith, Chris},
  year={2013},
  publisher={Oxford University Press}
}

@book{cohen1988statistical,
  title = {Statistical {{Power Analysis}} for the {{Behavioral Sciences}}},
  author = {Cohen, Jacob},
  year = 1988,
  edition = {2},
  publisher = {Routledge},
  address = {New York},
  doi = {10.4324/9780203771587},
  isbn = {978-0-203-77158-7}
}

@inproceedings{candela2017planetary,
  title={Planetary robotic exploration driven by science hypotheses for geologic mapping},
  author={Candela, Alberto and Thompson, David and Dobrea, Eldar Noe and Wettergreen, David},
  booktitle={2017 IEEE/RSJ International Conference on Intelligent Robots and Systems (IROS)},
  pages={3811--3818},
  year={2017},
  organization={IEEE}
}

@article{koopman1931hamiltonian,
  title = {Hamiltonian {{Systems}} and {{Transformation}} in {{Hilbert Space}}},
  author = {Koopman, B. O.},
  year = 1931,
  month = may,
  journal = {Proceedings of the National Academy of Sciences},
  volume = {17},
  number = {5},
  pages = {315--318},
  issn = {0027-8424, 1091-6490},
  doi = {10.1073/pnas.17.5.315},
  urldate = {2026-04-10},
}

@article{brunton2022modern,
  title = {Modern {{Koopman Theory}} for {{Dynamical Systems}}},
  author = {Brunton, Steven L. and Budi{\v s}i{\'c}, Marko and Kaiser, Eurika and Kutz, J. Nathan},
  year = 2022,
  month = may,
  journal = {SIAM Review},
  volume = {64},
  number = {2},
  pages = {229--340},
  issn = {0036-1445, 1095-7200},
  doi = {10.1137/21M1401243},
}

@article{mangalore2025neuromorphic,
  title = {Neuromorphic {{Quadratic Programming}} for {{Efficient}} and {{Scalable Model Predictive Control}}: {{Towards Advancing Speed}} and {{Energy Efficiency}} in {{Robotic Control}}},
  shorttitle = {Neuromorphic {{Quadratic Programming}} for {{Efficient}} and {{Scalable Model Predictive Control}}},
  author = {Mangalore, Ashish Rao and Guerra, Gabriel Andres Fonseca and Risbud, Sumedh R. and Stratmann, Philipp and Wild, Andreas},
  year = 2025,
  month = jun,
  journal = {IEEE Robotics \& Automation Magazine},
  volume = {32},
  number = {2},
  pages = {69--79},
  issn = {1070-9932, 1558-223X},
  doi = {10.1109/MRA.2024.3415005},
  urldate = {2026-04-10},
}

@article{brunton2016discovering,
  title = {Discovering Governing Equations from Data by Sparse Identification of Nonlinear Dynamical Systems},
  author = {Brunton, Steven L. and Proctor, Joshua L. and Kutz, J. Nathan},
  year = 2016,
  month = apr,
  journal = {Proceedings of the National Academy of Sciences},
  volume = {113},
  number = {15},
  pages = {3932--3937},
  issn = {0027-8424, 1091-6490},
  doi = {10.1073/pnas.1517384113},
  urldate = {2026-04-10},
}

@inproceedings{dumont2020accurate,
  title={Accurate representation for spatial cognition using grid cells},
  author={Dumont, Nicole Sandra-Yaffa and Eliasmith, Chris},
  booktitle={42nd Annual Meeting of the Cognitive Science Society. Toronto, ON: Cognitive Science Society},
  pages={2367--2373},
  year={2020}
}

@article{voelker2021simulating,
  title={Simulating and predicting dynamical systems with spatial semantic pointers},
  author={Voelker, Aaron R and Blouw, Peter and Choo, Xuan and Dumont, Nicole Sandra-Yaffa and Stewart, Terrence C and Eliasmith, Chris},
  journal={Neural Computation},
  volume={33},
  number={8},
  pages={2033--2067},
  year={2021},
  publisher={MIT Press One Rogers Street, Cambridge, MA 02142-1209, USA journals-info~…}
}

@article{kleyko2021vector,
  title={Vector Symbolic Architectures as a Computing Framework for Nanoscale Hardware},
  author={Kleyko, Denis and Davies, Mike and Frady, E Paxon and Kanerva, Pentti and Kent, Spencer J and Olshausen, Bruno A and Osipov, Evgeny and Rabaey, Jan M and Rachkovskij, Dmitri A and Rahimi, Abbas and others},
  journal={arXiv preprint arXiv:2106.05268},
  year={2021}
}

@article{kleyko2021surveyI,
  title={A Survey on Hyperdimensional Computing aka Vector Symbolic Architectures, Part {I}: Models and Data Transformations},
  author={Kleyko, Denis and Rachkovskij, Dmitri A and Osipov, Evgeny and Rahimi, Abbas},
  journal={ACM Computing Surveys (CSUR)},
  year={2021},
  publisher={ACM New York, NY}
}

@article{kleyko2021surveyII,
  title={A Survey on Hyperdimensional Computing aka Vector Symbolic Architectures, Part {II}: Applications, Cognitive Models, and Challenges},
  author={Kleyko, Denis and Rachkovskij, Dmitri A and Osipov, Evgeny and Rahimi, Abbas},
  journal={arXiv preprint arXiv:2112.15424},
  year={2021}
}

@article{schlegel2022comparison,
  title={A comparison of vector symbolic architectures},
  author={Schlegel, Kenny and Neubert, Peer and Protzel, Peter},
  journal={Artificial Intelligence Review},
  volume={55},
  number={6},
  pages={4523--4555},
  year={2022},
  publisher={Springer}
}

@article{frady2021computing,
  title={Computing on functions using randomized vector representations},
  author={Frady, E Paxon and Kleyko, Denis and Kymn, Christopher J and Olshausen, Bruno A and Sommer, Friedrich T},
  journal={arXiv preprint arXiv:2109.03429},
  year={2021}
}

@article{plate1992holographic,
  title={Holographic recurrent networks},
  author={Plate, Tony A},
  journal={Advances in neural information processing systems},
  volume={5},
  year={1992}
}

@article{thompson2008intelligent,
  title={Intelligent maps for autonomous kilometer-scale science survey},
  author={Thompson, David R and Wettergreen, David},
  year={2008},
  publisher={Carnegie Mellon University}
}

@article{furlong2023modelling,
  title={Modelling neural probabilistic computation using vector symbolic architectures},
  author={Furlong, P Michael and Eliasmith, Chris},
  journal={Cognitive Neurodynamics},
  pages={1--24},
  year={2023},
  publisher={Springer}
}

@article{rahimi2007random,
  title={Random Features for Large-Scale Kernel Machines.},
  author={Rahimi, Ali and Recht, Benjamin and others},
  journal={NIPS},
  volume={3},
  number={4},
  pages={5},
  year={2007},
  organization={Citeseer}
}

@inproceedings{howard2006trajectory,
  title={Trajectory and spline generation for all-wheel steering mobile robots},
  author={Howard, Thomas M and Kelly, Alonzo},
  booktitle={2006 IEEE/RSJ International Conference on Intelligent Robots and Systems},
  pages={4827--4832},
  year={2006},
  organization={IEEE}
}

@inproceedings{kelly2007terrain,
  title={Terrain Aware Inversion of Predictive Models for Planetary Rovers},
  author={Kelly, Alonzo and Howard, Tom},
  booktitle={Proceedings of the NASA Science and Technology Conference},
  year={2007}
}

@inproceedings{lenz2015deepmpc,
  title={Deep{MPC}: Learning deep latent features for model predictive control.},
  author={Lenz, Ian and Knepper, Ross A and Saxena, Ashutosh},
  booktitle={Robotics: Science and Systems},
  volume={10},
  pages={25},
  year={2015},
  organization={Rome, Italy}
}

@inproceedings{damm2023terrain,
  title={Terrain-Aware Kinodynamic Planning with Efficiently Adaptive State Lattices for Mobile Robot Navigation in Off-Road Environments},
  author={Damm, Eric R and Gregory, Jason M and Lancaster, Eli S and Sanchez, Felix A and Sahu, Daniel M and Howard, Thomas M},
  booktitle={2023 IEEE/RSJ International Conference on Intelligent Robots and Systems (IROS)},
  pages={9918--9925},
  year={2023},
  organization={IEEE}
}

@book{anderson1990optimal,
  title     = {Optimal Control: Linear Quadratic Methods},
  author    = {Anderson, Brian D. O. and Moore, John B.},
  year      = {1990},
  publisher = {Prentice Hall},
  address   = {Englewood Cliffs, NJ},
  note      = {Reprinted by Dover, 2007}
}

@ARTICLE{berberich2022linearizedMPC,
  author={Berberich, Julian and Köhler, Johannes and Müller, Matthias A. and Allgöwer, Frank},
  journal={IEEE Transactions on Automatic Control}, 
  title={Linear Tracking {MPC} for Nonlinear Systems—Part {I}: The Model-Based Case}, 
  year={2022},
  volume={67},
  number={9},
  pages={4390-4405},
  doi={10.1109/TAC.2022.3166872}}

@INPROCEEDINGS{bemporad2000explicitMPC,
  author={Bemporad, A. and Morari, M. and Dua, V. and Pistikopoulos, E.N.},
  booktitle={Proceedings of the 2000 American Control Conference. ACC (IEEE Cat. No.00CH36334)}, 
  title={The explicit solution of model predictive control via multiparametric quadratic programming}, 
  year={2000},
  volume={2},
  number={},
  pages={872-876},
  doi={10.1109/ACC.2000.876624}}

@INPROCEEDINGS{wang2001laguerreMPC,
  author={Liuping Wang},
  booktitle={Proceedings of the 2001 American Control Conference. (Cat. No.01CH37148)}, 
  title={Discrete time model predictive control design using {Laguerre} functions}, 
  year={2001},
  volume={3},
  number={},
  pages={2430-2435},
  doi={10.1109/ACC.2001.946117}}

@ARTICLE{el-sayyah2022linearizedLagMPC,
  author={El-Sayyah, Mahmoud and Saad, Mohamad R. and Saad, Maarouf},
  journal={IEEE Access}, 
  title={Enhanced {MPC} for Omnidirectional Robot Motion Tracking Using {Laguerre} Functions and Non-Iterative Linearization}, 
  year={2022},
  volume={10},
  number={},
  pages={118290-118301},
  doi={10.1109/ACCESS.2022.3220240}}

@ARTICLE{elnagar1995pseudospectralMPC,
  author={Elnagar, G. and Kazemi, M.A. and Razzaghi, M.},
  journal={IEEE Transactions on Automatic Control}, 
  title={The pseudospectral {Legendre} method for discretizing optimal control problems}, 
  year={1995},
  volume={40},
  number={10},
  pages={1793-1796},
  doi={10.1109/9.467672}}

@inproceedings{damberger2025legendre,
  title={Model Predictive Control in the {Legendre} Domain},
  author={Damberger, Graeme and Eliasmith, Chris},
  booktitle={2025 American Control Conference (ACC)},
  pages={97--102},
  year={2025},
  organization={IEEE}
}

@article{kraft1988software,
  title={A software package for sequential quadratic programming},
  author={Kraft, Dieter},
  journal={Forschungsbericht- Deutsche Forschungs- und Versuchsanstalt fur Luft- und Raumfahrt},
  year={1988}
}

@article{prentice2009belief,
  title={The belief roadmap: Efficient planning in belief space by factoring the covariance},
  author={Prentice, Samuel and Roy, Nicholas},
  journal={The International Journal of Robotics Research},
  volume={28},
  number={11-12},
  pages={1448--1465},
  year={2009},
  publisher={Sage Publications Sage UK: London, England}
}

@inproceedings{williams2017information,
  title = {Information Theoretic {{MPC}} for Model-Based Reinforcement Learning},
  booktitle = {2017 {{IEEE International Conference}} on {{Robotics}} and {{Automation}} ({{ICRA}})},
  author = {Williams, Grady and Wagener, Nolan and Goldfain, Brian and Drews, Paul and Rehg, James M. and Boots, Byron and Theodorou, Evangelos A.},
  year = 2017,
  month = may,
  pages = {1714--1721},
  doi = {10.1109/ICRA.2017.7989202},
  urldate = {2026-05-02},
}

@article{williams2017model,
  title = {Model {{Predictive Path Integral Control}}: {{From Theory}} to {{Parallel Computation}}},
  shorttitle = {Model {{Predictive Path Integral Control}}},
  author = {Williams, Grady and Aldrich, Andrew and Theodorou, Evangelos A.},
  year = 2017,
  month = feb,
  journal = {Journal of Guidance Control Dynamics},
  volume = {40},
  pages = {344--357},
  issn = {0731-5090},
  doi = {10.2514/1.G001921},
}

@inproceedings{chua2018deep,
  title = {Deep {{Reinforcement Learning}} in a {{Handful}} of {{Trials}} Using {{Probabilistic Dynamics Models}}},
  booktitle = {Advances in {{Neural Information Processing Systems}}},
  author = {Chua, Kurtland and Calandra, Roberto and McAllister, Rowan and Levine, Sergey},
  year = 2018,
  volume = {31},
  publisher = {Curran Associates, Inc.},
}

@inproceedings{abreu2024neuromorphic,
  title = {Neuromorphic {{Programming}}: {{Emerging Directions}} for {{Brain-Inspired Hardware}}},
  shorttitle = {Neuromorphic {{Programming}}},
  booktitle = {2024 {{International Conference}} on {{Neuromorphic Systems}} ({{ICONS}})},
  author = {Abreu, Steven and Pedersen, Jens E.},
  year = 2024,
  month = jul,
  pages = {358--365},
  doi = {10.1109/ICONS62911.2024.00061},
  urldate = {2024-12-06},
}

@article{furlong2026compositional,
  title={Compositional neurosymbolic representations enable efficient active exploration},
  author={Furlong, P Michael and Dumont, Nicole S-Y and Antonova, Rika and Orchard, Jeff and Eliasmith, Chris},
  journal={Nature Communications},
  year={2026},
  publisher={Nature Publishing Group UK, London}
}

\end{document}